\documentclass[11pt]{article}

\usepackage[preprint]{acl}

\usepackage{latexsym}

\usepackage[T5]{fontenc}

\usepackage[utf8]{inputenc}

\usepackage{microtype}

\usepackage{inconsolata}

\usepackage{graphicx}

\usepackage{xspace}
\usepackage{booktabs}
\usepackage{siunitx}
\usepackage{multirow}
\usepackage{etoolbox}
\robustify{\bfseries}  

\usepackage{array}
\usepackage{collcell}
\usepackage{mfirstuc}
\usepackage{enumitem}

\usepackage[english,bidi=default]{babel} 
\babelfont{rm}{TeXGyreTermesX} 
\babelprovide[import]{hindi}
\babelfont[*devanagari]{rm}[
BoldFont = Shobhika-Bold.otf,
]{Shobhika-Regular.otf}
\babelprovide[import]{urdu}
\babelfont[*arabic]{rm}[
BoldFont       = Amiri-Bold.ttf,
ItalicFont     = Amiri-Italic.ttf,
BoldItalicFont = Amiri-BoldItalic.ttf,
]{Amiri-Regular.ttf}
\babelprovide[import]{vietnamese}

\usepackage{cleveref}
\crefname{enumi}{step}{steps}
\Crefname{enumi}{Step}{Steps}

\usepackage{lipsum}

\title{How Well Can LLMs Translate Emergency Warnings? An Evaluation of Translation Quality Using Human Error Annotations}

\author{Kemal Kurniawan, Hassan Ali\textsuperscript{*}, Ali Almutairi\textsuperscript{*}, Ghadir Alselwi\textsuperscript{*}, Umar Farooq\textsuperscript{*}, \\ {\bf Yongwei Guo\textsuperscript{*}, David Y. Liu\textsuperscript{*}, Duke Nguyen\textsuperscript{*}, Quang Minh Phan\textsuperscript{*}, Devansh Rastogi\textsuperscript{*},} \\ {\bf Muhammad Raheel Raza\textsuperscript{*}, Amrita Singh\textsuperscript{*}, Dipankar Srirag\textsuperscript{*}, Basem Suleiman\textsuperscript{*},} \\ {\bf Dang-Khoa Tran\textsuperscript{*}, Haokai Zhao\textsuperscript{*}, Aditya Joshi, Rahat Masood, Gustavo Batista,} \\ {\bf Salil Kanhere} \\
School of Computer Science and Engineering, University of New South Wales \\
\small{\textbf{Correspondence:} \href{mailto:aditya.joshi@unsw.edu.au}{aditya.joshi@unsw.edu.au}}
}

\newcommand{\crisitext}{\textsc{CrisiText}\xspace}
\newcommand{\sev}[1]{\textit{\MakeTitlecase{#1}}}  
\newcolumntype{V}{>{\collectcell\sev}l<{\endcollectcell}}
\newcommand{\errcat}[1]{\textit{\capitalisewords{#1}}}  
\newcolumntype{E}{>{\collectcell\errcat}l<{\endcollectcell}}
\newcommand{\capleg}[1]{\textit{#1}}  
\newcommand{\prompt}[1]{`#1'}  
\newcommand{\hin}[1]{\foreignlanguage{hindi}{#1}}
\newcommand{\urdu}[1]{\foreignlanguage{urdu}{#1}}
\newcommand{\viet}[1]{\textit{\foreignlanguage{vietnamese}{#1}}}
\newcommand{\human}[1]{\textit{#1}}  

\begin{document}
\maketitle
{%
\renewcommand{\thefootnote}{\fnsymbol{footnote}}%
\footnotetext[1]{Equal contribution.}%
}
\begin{abstract}
LLMs' capabilities for emergency warning translation and their evaluation remain understudied. We annotate translations of \crisitext dataset samples using MQM, identify common error categories, and meta-evaluate LLM-based metrics. We show that despite their high-quality translations, LLMs still struggle with emergency-critical information. We also show that while LLM-as-a-judge correlates best with humans, the correlation remains moderate for judging individual translations. Our work highlights opportunities to improve LLM-based machine translation of emergency warnings.\footnote{Code and data are available at \url{https://doi.org/10.5281/zenodo.25355159}.}  
\end{abstract}

\section{Introduction}

In multicultural countries such as Australia~\citep{smolicz1997}, machine translation~(MT) can significantly streamline emergency warning communication to different language communities~\cite{federici2022translating}. In such situations, the stakes are high: a delay in warning communication could result in serious harm or even death. While professional translations can be prepared ahead of time, unforeseen emergencies may require urgent new translations. MT therefore emerges as an attractive approach in this setting~\citep{lankford2024,castaldo2026a,ticona2026}.

Despite this potential, MT for emergency warnings has received little attention. Premier machine translation venues such as WMT have focused on news, social, and conversational domains~\citep[\textit{inter alia}]{freitag2023,freitag2024,lavie2025}. Furthermore, existing work on emergency warning translation has relied primarily on reference-based automatic metrics ~\citep{lankford2024,staiano2025,castaldo2026a,ticona2026,gonella2026a}. These metrics tend to correlate poorly with human judgements~\citep{freitag2023,freitag2024}, which is why recent MT work has increasingly shifted to LLM-based reference-free metrics~\citep{kocmi2023,kocmi2023a} for their performance and ability to include domain-specific criteria. However, the effectiveness of reference-free metrics in the emergency domain remains unclear. In addition, prior work on LLM translation in this domain has focused on only one error category~\citep{ticona2026}, leaving our understanding of LLM capabilities for the task incomplete.

\begin{figure*}
    \centering
    \includegraphics[width=0.9\linewidth]{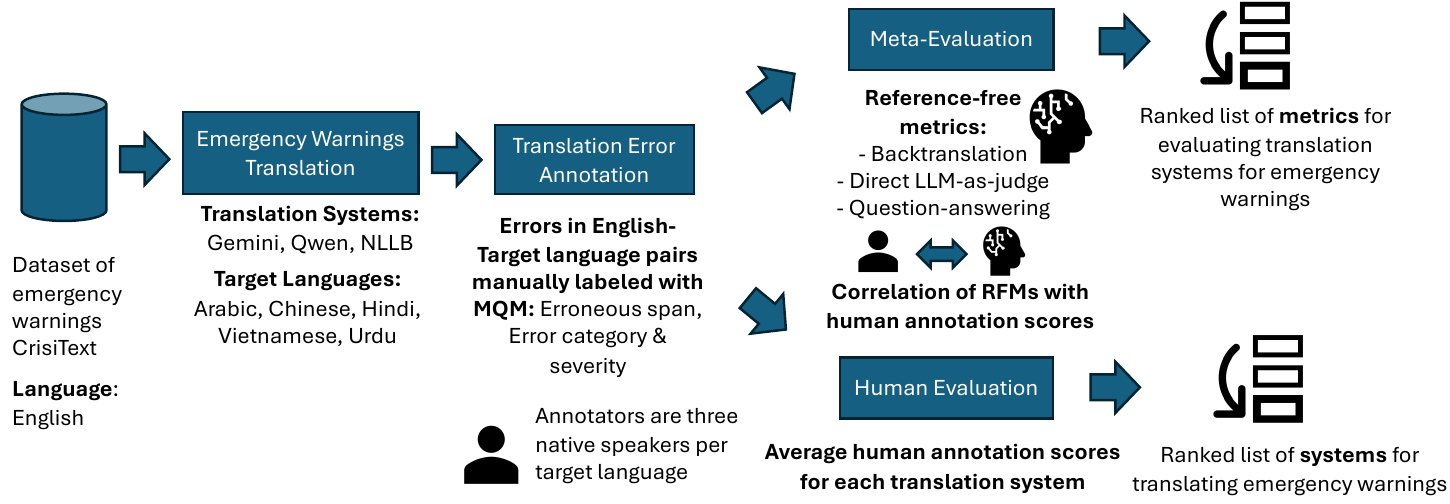}
    \caption{Overview of our methodology.}\label{fig:method}
\end{figure*}

To address these gaps, we \textbf{meta-evaluate LLM-based reference-free metrics} to assess how accurately they reflect human judgements of emergency warning translations and \textbf{evaluate LLM translation systems} using a standard translation error taxonomy. \Cref{fig:method} shows an overview of our methodology. First, we automatically translate English emergency warning messages into the five languages most commonly spoken in Australia, other than English. Then, native speakers of each language (3 per language) annotate the translations using the Multidimensional Quality Metrics~\citep[MQM;][]{lommel2014} taxonomy. We then automatically assess the translations using various LLM-based, reference-free metrics. These include a recently proposed QA-based evaluation~\citep{ki2025} that we adapt to reflect the approach used to evaluate emergency warning translations in prior work~\citep{hajek2024}. Next, we meta-evaluate the metrics against the MQM annotations. Finally, we evaluate the LLM translation systems using the MQM annotations and error taxonomy.

Our results show that \textbf{direct LLM-as-a-judge
correlates best with human annotations} on average, suggesting its effectiveness in the emergency domain. However, \textbf{the correlation remains moderate when estimating the quality of individual translations}, highlighting opportunities for future work. In addition, our MQM evaluation shows that \textbf{LLMs generally produce the highest-quality translations}, but there is still \textbf{room for improvement in accuracy and style}, especially when translating critical emergency-specific information such as location names and calls to action.

\section{Related Work}

Prior work has examined machine translation in emergency and crisis scenarios. \citet{lankford2024} fine-tuned multilingual LLMs and found that they performed best for low-resource languages. \citet{ticona2026} evaluated LLMs and dedicated MT systems and found that both struggle in the crisis domain and can alter the level of urgency conveyed in the English source text. \citet{castaldo2026a} took a different approach: rather than translating into the languages spoken by target communities, they translated into simplified English, arguing that it could serve as a \textit{lingua franca}. However, these studies relied on reference-based metrics for evaluation, which require reference translations that may be difficult to obtain in an unforeseen emergency. In this work, we instead focus on reference-free metrics and investigate how well they perform in the emergency domain. Evaluation in this domain is challenging because it requires accurate communication of locations, urgency, and appropriate actions, which may be less critical in other domains.

Prior studies have also involved human participants in translation evaluation. \citet{hajek2024} evaluated Google Translate outputs in four languages by asking speakers of those languages to answer multiple-choice questions assessing actionability and comprehension. However, they analysed only three examples, limiting the study's statistical power. In contrast,~\citet{staiano2025} used a larger set of Italian emergency warnings and evaluated ChatGPT and Google Translate for translation into English. Their evaluation incorporated human annotations based on a translation error taxonomy.
Our work similarly uses a translation error taxonomy and human annotations to evaluate translation systems. However, we focus on translation from English into other languages and also conduct a meta-evaluation of reference-free metrics, which is a key contribution of our work.

\section{Emergency Warnings Translation}

We source warning messages from the \crisitext dataset, which consists of expert-validated, synthetic, US-centric English warning messages covering natural disasters and terrorist attacks ~\citep{gonella2026}. We select \crisitext because our preliminary analysis shows that it contains a much higher proportion of messages with calls to action than other datasets.\footnote{Roughly \qty{98}{\percent}, as opposed to \qty{53}{\percent} for the ITALERT dataset~\citep{staiano2025}.}

We sample 40 messages\footnote{We sample across all data splits in \crisitext.} from \crisitext and automatically translate each into five of the most commonly spoken non-English languages in Australia: Arabic (MSA), Chinese (Mandarin), Hindi, Vietnamese, and Urdu. For each language, we use three translation systems: Gemini 3.7 Flash~\citep{google2026gemini37flash}, Qwen 3.8 Flash~\citep{qwen3.8flashnext}, and NLLB \citep{costa-jussa2022}.\footnote{For NLLB, we use the distilled and quantised version available at \url{https://github.com/winstxnhdw/nllb-api}. We use the default generation hyperparameters (e.g.,\ temperature) for all models.} The first two are general-purpose LLMs, while NLLB is a dedicated translation model and serves as our baseline. These systems represent different model providers and both closed- and open-weight models. We get a total of $40\times 3=120$ message--translation pairs for each language, yielding 600 translations for the five languages.

\section{Translation Error Annotation}

To obtain human judgements, we annotate each message--translation pair for errors using Multidimensional Quality Metrics~\citep[MQM;][]{lommel2014} which has been successfully used in prior work~\citep{freitag2021a}. We use MQM version 2.0, the latest version available at the time of our study. Annotating a message--translation pair using MQM involves four steps: (1) selecting the top-level error categories, (2) highlighting text spans corresponding to each category, (3) selecting the sub-level error category for each identified error, and (4) rating the severity of each error. We use the MQM Core typology\footnote{\url{https://www.themqm.org/mqm-pillars/the-mqm-core-typology/}} because it has fewer categories and is simpler to apply. We remove some sub-level error categories that are not relevant to our task (e.g.,\ those requiring external terminology or style references). We assign errors one of three severity ratings: \sev{neutral}, \sev{minor}, and \sev{major}~(defined in \Cref{sec:mqm-severity}).

Each language has three annotators, each of whom annotates every message--translation pair. All annotators are fluent in English, are native speakers of their respective languages, and have completed secondary education; most are currently enrolled in tertiary education. Each annotator annotates only one language, for a total of 15 annotators across all languages. Before annotation begins, we run a training session to introduce the task, the annotation tool~\citep{heineman2023}, and common errors identified in our preliminary small-scale annotation. Most annotators attend in person or online while three watch the session recording.\footnote{One Urdu annotator also briefly discussed the task with another Urdu annotator before starting.}

We divide the annotation into four stages with increasing numbers of message--translation pairs.\footnote{12, 24, 36, and 48 pairs, respectively.} We group pairs corresponding to the same message, assign them to the same stage, and present them one by one, sequentially. Thus, each annotator sees the same message with its three different translations consecutively.\footnote{An exception is the first stage, where translations of the same message may appear in random order.} The order of the translations in each group is randomised. This follows the pseudo-side-by-side strategy used in the WMT24 Metrics Shared Task \citep{freitag2024}, whose meta-evaluation strategy we also adopt in \Cref{sec:meta-eval}. Annotators spend an average of 3--4 minutes on each pair.

We note that the annotation task is highly subjective. We anticipate that two annotators may disagree at every possible step of the task: the top-level error, the text spans, the sub-level error, and the severity rating.
The annotation training aims to reduce subjectivity arising from task misunderstanding. Furthermore, we encourage discussions among annotators of the same language about message--translation pairs with substantial disagreements in the first annotation stage, which lead to revisions and improved agreement in subsequent stages. Importantly, the MQM typology includes a severity rating for subjective preference (\sev{neutral}, see \Cref{sec:mqm-severity}), which does not affect subsequent meta-evaluation (\Cref{sec:meta-eval}) or human evaluation (\Cref{sec:human-eval}). Inter-annotator agreement (measured using $\alpha$) ranges from \numrange{0.31}{0.67} across languages, broadly consistent with values reported in prior MQM work~\citep{freitag2021a}.\footnote{We calculate $\alpha$ using the human scores employed in \Cref{sec:meta-eval,sec:human-eval} to better reflect their downstream use. We therefore use squared difference as the metric appropriate for interval data. These values are not directly comparable to those in the cited prior work, which binned the scores and calculated pairwise agreement across the bins. However, we report them for reference.}

\section{Meta-Evaluation}\label{sec:meta-eval}
In this section, we meta-evaluate three types of LLM-based reference-free metrics for assessing emergency warning translations.

\subsection{Methodology}\label{sec:meta-eval-method}

Our meta-evaluation largely follows the WMT24 Metrics Shared Task \citep{freitag2024}, a competition in which participants submit automatic translation evaluation metrics that are assessed against human MQM annotations.\footnote{We use its official implementation available at \url{https://github.com/google-research/mt-metrics-eval}.} We calculate a human score for each annotated message--translation pair by converting each error annotation into a scalar value based on its category and severity rating and summing these values. We then compute a metric score for each message--translation--metric tuple. These steps produce one human score and one metric score for each message--translation pair. We call these \textit{segment-level} scores, which we average across pairs from the same translation system~(e.g.,\ Gemini) to obtain the corresponding \textit{system-level} scores.

To convert error categories and severity ratings into scalar values, we largely adopt the shared task's weighting scheme, which has been shown to produce stable rankings \citep{freitag2021a}. In general, \sev{neutral}, \sev{minor}, and \sev{major} are assigned values of 0, 1, and 5, respectively. One exception is surface-level error categories, such as punctuation, for which \sev{minor} is assigned a value of 0.1.\footnote{Specifically, \errcat{linguistic convention} and \errcat{design markup} top-level categories.} We also define \emph{critical} translation errors as the only annotated error in a translation belonging to the \errcat{mistranslation} subcategory, spanning more than 50\% of the translation, and rated as \sev{major}. These critical errors correspond to the \errcat{non-translation} category in the shared task and are assigned a weight seven times that of \sev{major} errors.\footnote{Determined from the most frequent maximum number of errors across languages, similar to the shared task.}

Meta-evaluation is performed by calculating the correlation between human and metric scores, using variants of pairwise accuracy that measure the fraction of system or segment pairs for which human and metric rankings agree. The system-level metric uses soft pairwise accuracy that incorporates the $p$-value as a confidence measure~\citep{thompson2024}, while the segment-level metric uses a variant of Kendall $\tau$ that handles ties~\citep{deutsch2023}.

Following the shared task, we define a meta-evaluation ``task'' for each combination of target language and level, with a special ``overall'' task that averages the correlation across tasks. For each task, we sort metrics in descending order of correlation and assign the same rank (starting from rank 1) if the correlation difference is not statistically significant ($\alpha=0.05$).

\subsection{Reference-Free Metrics}\label{sec:meta-eval-metrics}

We meta-evaluate three types of reference-free evaluation: backtranslation, direct evaluation, and question-answering (QA). For backtranslation, we automatically translate each translation back into English and rate its similarity to the original English message. For direct evaluation, we use an LLM to judge the translation's quality against the source English message.

The QA-based evaluation is inspired by prior work that assessed warning message translation quality by asking human participants questions about the translated messages to assess their comprehension~\citep{hajek2024}. However, rather than involving human participants, we instead automate the entire pipeline using LLMs by adopting AskQE~\citep{ki2025}. For each message--translation pair, the process involves five steps:
\begin{enumerate}[nosep,leftmargin=*,labelsep=0.2em]
    \item Generate a set of atomic facts from the message,\label{step:gen-facts}
    \item Discard facts that contradict the message,\label{step:nli}
    \item Generate a set of questions for each retained fact,\label{step:qg}
    \item Answer each question with two distinct contexts: the English message and its backtranslation, and\label{step:qa}
    \item Rate the similarity between the two answers.\label{step:cmp-ans}
\end{enumerate}
Intuitively, a high-quality translation should produce answers very similar to those obtained from the original English message, indicating that the meaning is preserved. \Cref{step:gen-facts,step:nli,step:qa,step:qg} are performed by LLMs, while \Cref{step:cmp-ans} uses the word-level F\textsubscript{1} score, which has performed well in prior work \citep{ki2025}. Metric and human scores differ in orientation because the latter are derived from errors (lower means better). Thus, we flip the sign of the human scores before meta-evaluation.

\paragraph{Estimated human performance}

We estimate human meta-evaluation performance to provide a realistic upper bound on correlation. Using a leave-one-annotator-out approach, we iteratively treat each annotator for a given language as a ``metric'' and meta-evaluate their scores against those of the other two annotators. We then average the results across annotators to obtain the estimate. We exclude this estimate from the ranking.

\subsubsection{Models}\label{sec:models}

We explore Claude Haiku 5.5 \citep{anthropic2026haiku55} and GLM 5.3 Flash \citep{zeng2026} as backtranslation models. To assess similarity between the backtranslation and the source English message, we use BLEU \citep{papineni2002a}, chrF++~\citep{popovic2017}, and LLM-as-a-judge~\citep{kocmi2023a,zheng2023}, with the first two serving as baselines. We test GPT-6.1 Sol~\citep{openai2026gpt61sol} and DeepSeek v4 Pro 0813~\citep{xu2026a} as judge models for both backtranslation and direct evaluation. We prompt them to \prompt{rate how faithful the (back)translation preserves the meaning of the source text, as a whole: every part of the message that carries meaning, whatever role it plays} on a scale from zero (\prompt{meaning lost}) to one~(\prompt{fully preserved}).

For the QA-based evaluation, we prompt GPT 4o mini \citep{openai2024gpt4omini} to \prompt{identify a list of atomic facts from the source text} in \Cref{step:gen-facts}, following \citet{ki2025}, and use Jev 1.13 \citep{typesafe2026jev} to check for contradictions in \Cref{step:nli}. We experiment with prompting GPT-6.1 Sol and DeepSeek v4 Pro 0813 to \prompt{generate a list of relevant questions from the source text and its facts} in \Cref{step:qg} and to \prompt{answer the questions using only the given context} in \Cref{step:qa}. For the latter, the prompt also instructs the model not to use outside knowledge. Thus, we explore the same set of models for (a)~the judges in the backtranslation and direct evaluations and (b)~the question generators and answerers in the QA-based evaluation. All prompts are zero-shot.

\subsubsection{Aspect-Based Prompting}\label{sec:aspect-based-prompt}

To investigate whether domain-specific criteria are useful, we test an aspect-based prompting method that incorporates two aspects of emergency warnings defined by the Australian Institute for Disaster Resilience: `inform the community of an impending or current threat' and `promote appropriate responsive actions' \citep{aidr2008}. Specifically, we prompt the judge models to \prompt{rate how well the translation preserves the information conveyed, and how well it preserves the call to action} in the source English message, and we average the ratings to obtain the metric score. For completeness, we also experiment with rating each aspect individually. In all cases, the rating range and endpoint definitions (\prompt{lost} vs \prompt{fully preserved}) remain the same as those used for the standard meaning preservation prompting in \Cref{sec:models}.

For the QA-based evaluation, we prompt either the fact generator in \Cref{step:gen-facts} to \prompt{identify a list of atomic facts from the source text, focusing on the two aspects of emergency alerts}, the question generator in \Cref{step:qg} to \prompt{generate a list of relevant questions from the source text and its facts, focusing on the two aspects of emergency alerts}, or both. In all cases, we include the definitions of the two aspects in the prompt.

\subsection{Results and Discussion}\label{sec:meta-eval-res}

\begin{table}\small
\centering
\begin{tabular}{@{}lS[table-format=1.1]S[table-format=1.2]@{}}
\toprule
{Type} & {Rank ($\downarrow$)} & {Corr ($\uparrow$)} \\
\midrule
\human{Human} & {---} & \human{0.79} \\
\midrule
Direct & 2.8 & 0.65 \\
Backtranslation & 3.4 & 0.62 \\
AskQE & 6.2 & 0.41 \\
\midrule
\multicolumn{3}{c}{\textit{Backtranslation baselines}} \\
\midrule
chrF++ & 6.5 & 0.35 \\
BLEU & 7.5 & 0.30 \\
\bottomrule
\end{tabular}
\caption{Average overall rank and correlation for each reference-free metric type. \human{Human} refers to the estimated human performance.}\label{tab:avg-rank-kind}
\end{table}

We report the average overall rank and correlation for each evaluation type in \Cref{tab:avg-rank-kind}~(\Cref{sec:full-meta-eval} provides the full results). The table shows that direct evaluation ranks higher than both backtranslation with LLM-as-a-judge and AskQE, suggesting it is an effective metric for emergency warning translation.
However, its correlation remains considerably lower than the estimated human performance, suggesting room for improvement.

Furthermore, the table shows that backtranslation using lexical-overlap metrics, such as BLEU and chrF++, ranks poorly. This finding is consistent with recent trends in machine translation evaluation \citep{freitag2023,freitag2024,lavie2025}.

Next, we report the average overall rank and correlation for each LLM-as-a-judge prompting method in backtranslation and direct evaluation in \Cref{tab:avg-rank-prompt}. The table shows that the aspect-based prompting slightly outperforms the meaning preservation prompting for backtranslation. In contrast, the meaning preservation prompting substantially outperforms the aspect-based counterpart for direct evaluation. This finding suggests that aspect-based prompting is mainly beneficial for
backtranslation, presumably because backtranslation may alter the meaning of the source English message, and the prompting
helps the judge focus on the relevant aspects. For direct evaluation, we speculate that modern LLM post-training already incorporates various criteria for judging translation quality, some of which may be more effective than the two emergency warning aspects alone. Therefore, aspect-based prompting may restrict the model's judgement to suboptimal criteria. We leave further investigation of this finding to future work. The table also shows that direct evaluation achieves a correlation only slightly below the estimated human performance, suggesting its effectiveness.

\begin{table}\small
\centering
\begin{tabular}{@{}llS[table-format=1.1]S[table-format=1.2]@{}}
\toprule
{Type} & {Prompting} & {Rank ($\downarrow$)} & {Corr ($\uparrow$)} \\
\midrule
\human{Human} & {---} & {---} & \human{0.79} \\
\midrule
\multirow[c]{4}{*}{Backtranslation} & aspect & 2.5 & 0.66 \\
 & meaning & 2.8 & 0.64 \\
 & inform & 3.2 & 0.64 \\
 & promote & 5.0 & 0.53 \\
\midrule
\multirow[c]{4}{*}{Direct} & meaning & 1.5 & 0.73 \\
 & aspect & 2.5 & 0.66 \\
 & inform & 3.0 & 0.64 \\
 & promote & 4.0 & 0.58 \\
\bottomrule
\end{tabular}
\caption{Average overall rank and correlation of each prompting method for backtranslation and direct evaluation with LLM-as-a-judge. \human{Human} refers to the estimated human performance. \textit{meaning} = meaning preservation prompt (\Cref{sec:models}), \textit{aspect} = aspect-based prompting (\Cref{sec:aspect-based-prompt}), \textit{inform}/\textit{promote} = same as \textit{aspect} but focuses on a single aspect.}\label{tab:avg-rank-prompt}
\end{table}

We observe that the average system-level correlation is \num{0.63}, higher than the segment-level correlation of \num{0.42}. This is expected because we only have three systems, resulting in only three pairwise comparisons. Consequently, a metric that predicts even one comparison correctly can achieve a non-negligible correlation. In contrast, we have 40 unique segments, each paired with three different translations. Thus, the number of pairwise comparisons is much higher, hindering a strong segment-level correlation. A similar trend has been reported in prior work \citep{freitag2024}.

\begin{figure}
    \centering
    \includegraphics[width=0.9\linewidth]{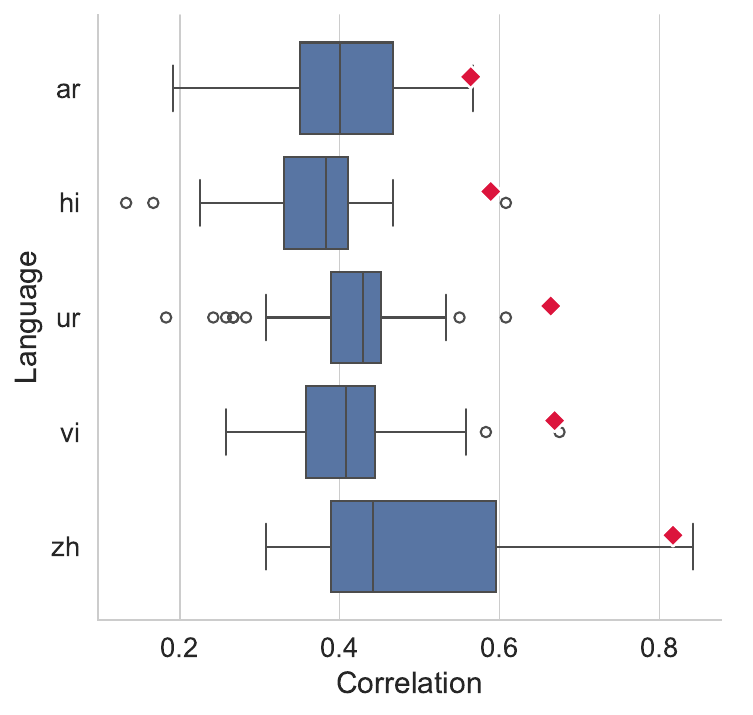}
    \caption{Distributions of segment-level correlations. Diamonds mark the estimated human performance.}
    \label{fig:seg-corr-dist}
\end{figure}

In \Cref{fig:seg-corr-dist}, the segment-level correlation distributions are generally concentrated around \num{0.4}, except for Chinese, where they typically range from \numrange{0.4}{0.6}. Most correlations are also considerably lower than the estimated human performance, especially for Hindi, Urdu, and Vietnamese, indicating a substantial need for better metrics. However, four metric variants match or exceed the estimate, one for each language except Urdu. For Hindi, Vietnamese, and Chinese, these variants use direct evaluation with GPT-6.1 Sol as the judge model. For Arabic, the variant uses AskQE with the aspect-based question generation prompt, Claude Haiku 5.5 as the backtranslator, and DeepSeek v4 Pro 0813 as the judge model. These findings suggest that a frontier LLM such as the GPT-6.1 Sol may be a good choice for direct evaluation when resources permit. We leave further investigation into AskQE's performance for Arabic to future work.

\section{Human Evaluation}\label{sec:human-eval}

\subsection{System Ranking}

We evaluate the translation systems using the human scores in \Cref{sec:meta-eval}. For each system, we average the human scores across segments (message--translation pairs) and report the results in \Cref{tab:sys-rank}.

The table shows that Gemini achieves the best score for Hindi, Urdu, and Chinese, while Qwen achieves the best score for Arabic and Vietnamese. That said, Gemini is also statistically comparable to Qwen for Arabic and Vietnamese. NLLB performs poorly, with much higher error scores across all languages. This finding suggests that LLMs may translate emergency messages better than dedicated translation models, consistent with trends observed in other domains \citep{kocmi2024}. However, this finding differs from \citet{ticona2026}, possibly because they relied on reference-based metrics, and we used a smaller version of NLLB. Our results also help explain why system-level correlations are generally higher than segment-level correlations in \Cref{sec:meta-eval-res}: metrics may more easily identify NLLB as the worst-performing system, contributing to higher system-level correlation.

The table also shows that Gemini's average error scores range from 0.16 to 2.34 across all languages. These scores are roughly equivalent to up to three \sev{minor} errors per translation, excluding surface-level errors. This result suggests that there is still room for improvement in machine translation for the emergency domain.

\begin{table}\small
    \centering
    \begin{tabular}{@{}llS[table-format=1.2, round-mode=places, round-precision=2]@{}}
    \toprule
    Language & System & {Score ($\downarrow$)} \\ 
    \midrule
    \multirow[c]{2.9}{*}{Arabic} & Qwen & \bfseries 1.2375 \\ 
     & Gemini & \bfseries 2.34 \\ 
     & NLLB & 4.1625 \\ 
    \midrule
    \multirow[c]{2.9}{*}{Hindi} & Gemini & \bfseries 1.034167 \\ 
     & Qwen & 2.400833 \\ 
     & NLLB & 3.646667 \\ 
    \midrule
    \multirow[c]{2.9}{*}{Urdu} & Gemini & \bfseries 1.095000 \\ 
     & Qwen & 2.231667 \\ 
     & NLLB & 5.131667 \\ 
    \midrule
    \multirow[c]{2.9}{*}{Vietnamese} & Qwen & \bfseries 1.567500 \\ 
     & Gemini & \bfseries 1.868333 \\ 
     & NLLB & 7.322500 \\ 
    \midrule
    \multirow[c]{2.9}{*}{Chinese} & Gemini & \bfseries 0.160000 \\ 
     & Qwen & 0.519167 \\ 
     & NLLB & 7.079167 \\ 
    \bottomrule
    \end{tabular}
    \caption{System rankings from human evaluation. A lower score is better. Gemini and Qwen refer to the 3.7 Flash and the 3.8 Flash versions, respectively. Boldfaced second-ranked score for a language means no statistically significant difference from the first-ranked one~(sign test with $\alpha=0.05$).}\label{tab:sys-rank}
\end{table}

\subsection{Error Categories}\label{sec:err-cats}

To better understand the systems' errors, we report the total number of errors for each MQM top-level category and language in \Cref{tab:common-errors}. We exclude NLLB because it is the worst-performing model, and we exclude errors with a severity rating of \sev{neutral} to avoid subjective preferences.

The table shows that the \errcat{accuracy} category accounts for most errors across languages. Chinese (zh) is an exception, where \errcat{accuracy} and \errcat{style} (grammatically correct but inappropriate) account for roughly equal numbers of errors. \errcat{style} also accounts for a substantial proportion of errors in Hindi and Vietnamese, compared with \errcat{accuracy}. This finding broadly aligns with \citet{staiano2025}, despite differences in language pairs and error taxonomies.

\begin{table}\small
\centering
\begin{tabular}{@{}E*{5}{r}@{}}
\toprule
\multicolumn{1}{@{}l}{Name} & ar & hi & ur & vi & zh \\
\midrule
\multicolumn{6}{c}{Top-level categories} \\
\addlinespace
accuracy & 84 & 122 & 85 & 136 & 15 \\
audience appropriateness & 0 & 0 & 1 & 0 & 0 \\
design markup & 9 & 0 & 14 & 0 & 0 \\
linguistic convention & 14 & 15 & 25 & 3 & 5 \\
locale convention & 1 & 4 & 0 & 0 & 9 \\
style & 6 & 50 & 8 & 40 & 20 \\
terminology & 11 & 12 & 26 & 0 & 1 \\
\midrule
\multicolumn{6}{c}{\errcat{accuracy} subcategories} \\
\addlinespace
addition & 10 & 3 & 6 & 18 & 1 \\
do not translate & 2 & 0 & 0 & 2 & 0 \\
mistranslation & 42 & 80 & 36 & 91 & 12 \\
omission & 8 & 5 & 1 & 6 & 2 \\
overtranslation & 12 & 4 & 7 & 6 & 0 \\
undertranslation & 8 & 4 & 30 & 11 & 0 \\
untranslated & 2 & 26 & 5 & 2 & 0 \\
\midrule
\multicolumn{6}{c}{\errcat{style} subcategories} \\
\addlinespace
awkward & 4 & 15 & 1 & 3 & 6 \\
inconsistent & 0 & 0 & 0 & 1 & 0 \\
register & 1 & 13 & 0 & 0 & 2 \\
unidiomatic & 1 & 22 & 7 & 36 & 12 \\
\bottomrule
\end{tabular}
\caption{Total number of errors produced by Gemini and Qwen (NLLB is excluded) with severity ratings of \sev{minor} or \sev{major} (non-subjective errors).}\label{tab:common-errors}
\end{table}

\begin{table*}\small
\centering
\begin{tabular}{@{}*{6}{l}p{4cm}@{}}
\toprule
Lang & 1 & 2 & 3 & 4 & 5 & 6 \\
\midrule
ar & Whole Foods & find & conditions &  &  &  \\
hi & evacuation & Madre & Severe & As of & active wildfire & avoid outdoor activities until confirmation that the storm has passed \\
ur & authorities & 9-1-1 & Be cautious & Flood Watch & active & Thrashers \\
vi & frostbite & by & ignition & Precaution & Emergency services & active \\
zh & Grand Isle &  &  &  &  &  \\
\bottomrule
\end{tabular}
\caption{Spans in the English messages highlighted by a majority (at least 2 out of 3) of annotators in each language.}\label{tab:majority-spans}
\end{table*}

In addition, Arabic, Hindi, and Urdu have much higher counts of \errcat{linguistic convention} (`linguistic well-formedness of the text') and \errcat{terminology} (failure to adhere to standard terms) errors. In contrast, these error categories are much less common in Vietnamese and Chinese. These findings suggest that LLMs generally struggle with producing accurate translations and that individual languages may present additional, language-specific challenges.

The table also shows that both Arabic and Urdu have some \errcat{design markup} errors. These are predominantly related to double-asterisk Markdown boldface markup that frequently appears at the beginning of English messages, but is often misplaced in the translations. We note that the reported counts are incomplete because we stopped annotating them once their high frequency became apparent, to avoid slowing down the annotation process. We hypothesise that LLMs struggle with right-to-left writing direction in both languages, and we leave further investigation for future work.

We also observe that \errcat{audience appropriateness} and \errcat{locale convention} error counts are low across all languages. The former refers to culture-specific references that the intended readers are unlikely to understand, while the latter concerns locale-specific formatting. Based on our manual observations, the low \errcat{audience appropriateness} counts may reflect the rarity of culture-specific references in the English warning messages. For \errcat{locale convention}, conversions between locales generally follow exact, well-defined rules, which may explain why LLMs perform well.

\subsection{\errcat{accuracy} Error Subcategories}

Next, we examine the error subcategories under \errcat{accuracy}, as reported in \Cref{tab:common-errors}. The table shows that \errcat{mistranslation} is the most common subcategory across all languages. This subcategory applies when the translation does not accurately represent the English source.
For example, Qwen translates \textit{evacuation} as \hin{स्थानांतरण}~(transliteration: sthanantaran; \textit{relocation}) in Hindi, which does not convey the same urgency as the English word.

Furthermore, the table shows that \errcat{undertranslation} is almost as common as \errcat{mistranslation} in Urdu. This subcategory applies when the translation is `inappropriately less specific' than the English source.
For example, Gemini translates the English word \textit{precaution} as \urdu{احتیاط} (translit.: ihtiyāt; \textit{caution}) in Urdu, which is less specific.

\subsection{\errcat{style} Error Subcategories}

We now examine \errcat{style} error subcategories, which account for a substantial proportion of errors in Hindi, Vietnamese, and Chinese. The error counts are reported in \Cref{tab:common-errors}. The table shows that most of these errors fall under the \errcat{unidiomatic} subcategory, which applies to translations that are `grammatical, but unnatural'.
For example, Gemini translates \textit{rock fall} in \textit{a rock fall caused by ongoing rainfall} as \viet{đá rơi} in Vietnamese, which is an unnatural word-for-word translation. A more idiomatic translation is \viet{sạt lở đá}, which can also mean rock slide or landslide.

Hindi also has relatively high counts of \errcat{awkward} and \errcat{register} errors, which refer to `excessive wordiness or overly embedded clauses, often due to inappropriate retention of source text style in the target text' and `a level of formality higher or lower than required' respectively.
For example, Qwen translates \textit{find safe shelter indoors} as \hin{सुरक्षित आश्रय के लिए घर के अंदर रहना चाहिए} (translit.: surakshit aashray ke liye ghar ke andar rahna chahiye), which retains the style of the English phrase, but \hin{सुरक्षित आश्रय} (translit.: surakshit aashray) is an unnatural translation of `safe shelter'.
Another example involves Qwen translating the word \textit{authorities} in the context of monitoring updates to \hin{प्राधिकरण} (transliteration: pradhikaran), a noun that may be considered too formal for Hindi speakers and may not be understood as referring to the relevant authorities, potentially weakening the urgency of the message. A more appropriate choice is \hin{स्थानीय अधिकारी} (transliteration: sthaniya adhikari), meaning \textit{local authority} expressed using more common words.

\subsection{Challenging English Spans}

We investigate whether certain English phrases consistently challenge translation. First, we examine text spans in the English messages that are highlighted by the majority of annotators across all languages. Specifically, at least 8 out of 15 annotators must highlight the span. As before, we exclude NLLB translations and \sev{neutral} errors. We find no such spans, suggesting that challenging English spans are largely language-specific.

Next, we examine text spans in the English messages that are highlighted by the majority of annotators within each language. Specifically, at least 2 out of 3 annotators must highlight the span. The complete list is shown in \Cref{tab:majority-spans}.

The table shows that Arabic and Chinese have the fewest challenging spans, possibly because both are traditionally considered high-resource languages~\citep{joshi2020a}. The other languages each have six spans, all coming from distinct messages. While this number may appear low, our dataset contains only 40 messages, so the fraction is substantial ($6/40=0.15$).

Some challenging spans include location names such as \textit{Whole Foods}, \textit{Madre} (from \textit{Sierra Madre}), \textit{Thrashers}, and \textit{Grand Isle}. They also include emergency domain-specific terms such as \textit{active wildfire}, \textit{9-1-1}, \textit{frostbite}, and \textit{Emergency services}. For Hindi, the sixth challenging span contains an entire call to action. These findings suggest that LLMs struggle to translate information that can be critical during emergencies.

\section{Conclusions}

In this paper, we investigate LLMs as judges and translators of emergency warnings. We annotate translations of English emergency warnings using the Multidimensional Quality Metrics taxonomy and use these annotations for assessing reference-free metrics and LLM translators. We find that LLM-as-a-judge correlates best with the MQM annotations and that, while LLMs generally produce the highest-quality translations, they still struggle to translate critical emergency information, such as location names and calls to action.

\section*{Limitations}

We stopped annotating \errcat{Design Markup} for Arabic and Urdu once its high frequency became apparent to avoid slowing down the annotation process. Consequently, its reported error counts in \Cref{tab:common-errors} are incomplete and may be lower than the actual counts. This error category may be the most common for Arabic and Urdu, rather than \errcat{Accuracy}, as reported in \Cref{sec:err-cats}. However, unlike \errcat{Accuracy} errors, \errcat{Design Markup} errors are surface-level and do not substantially affect the conveyed message. Therefore, our findings in \Cref{sec:err-cats} remain practically useful for improving LLM translation for emergency warnings.

\section*{Acknowledgment}
This project was funded by a research initiatives grant awarded by the School of Computer Science and Engineering at UNSW Sydney in 2026.

\bibliography{custom}

\appendix

\section{MQM Severity Rating Definitions}\label{sec:mqm-severity}

\Cref{tab:mqm-severity} defines each MQM severity rating used in this work.

\begin{table}\small
    \centering
    \begin{tabular}{@{}Vp{0.7\linewidth}@{}}
    \toprule
    \multicolumn{1}{@{}l}{Severity} & Definition \\
    \midrule
    neutral & Differs from your preferred translation but is an acceptable translation. \\
    \midrule
    minor & Does not seriously impede the usability, understandability, or reliability of the content for its intended purpose, but has a limited impact on, for example, accuracy, stylistic quality, consistency, fluency, clarity, or general appeal of the content. \\
    \midrule
    major & Seriously affects the understandability, reliability, or usability of the content for its intended purpose. \\
    \bottomrule
    \end{tabular}
    \caption{MQM severity ratings used in our work.}\label{tab:mqm-severity}
\end{table}

\section{Full Meta-Evaluation Result}\label{sec:full-meta-eval}

\Cref{tab:meta-eval} shows the full result of our meta-evaluation. It shows that the 1st-ranked metric overall is direct LLM-as-a-judge using GPT-6.1 Sol judge without aspect-based prompting. This metric is the sole 1st rank for all language--level pairs except the system-level evaluation on Arabic where it is ranked 2nd. Moreover, the table shows that all variants of direct and backtranslation with LLM-as-a-judge are ranked 5th or better overall. In contrast, all QA-based evaluation variants rank 6th or worse overall, except the best variant, which ranks 5th.

\begin{table*}\scriptsize
\centering
\begin{tabular}{@{}*{4}{l} S[table-format=1] @{\hspace{2pt}} S[table-format=0.2,print-zero-integer=false,round-mode=places,round-precision=2] *{10}{S[table-format=1] @{\hspace{2pt}} S[table-format=0.2,print-zero-integer=false,round-mode=places,round-precision=2]}@{}}
\toprule
\multicolumn{4}{c}{Metric} & \multicolumn{2}{c}{Overall} & \multicolumn{4}{c}{Arabic} & \multicolumn{4}{c}{Hindi} & \multicolumn{4}{c}{Urdu} & \multicolumn{4}{c}{Vietnamese} & \multicolumn{4}{c}{Chinese} \\
\cmidrule(lr){5-6} \cmidrule(lr){7-10} \cmidrule(lr){11-14} \cmidrule(lr){15-18} \cmidrule(lr){19-22} \cmidrule(l){23-26}
Type & Var & BT & Jdg & {Rnk} & {Avg} & \multicolumn{2}{c}{sys} & \multicolumn{2}{c}{seg} & \multicolumn{2}{c}{sys} & \multicolumn{2}{c}{seg} & \multicolumn{2}{c}{sys} & \multicolumn{2}{c}{seg} & \multicolumn{2}{c}{sys} & \multicolumn{2}{c}{seg} & \multicolumn{2}{c}{sys} & \multicolumn{2}{c}{seg} \\
 &  &  &  &  &  & {rnk} & {cor} & {rnk} & {cor} & {rnk} & {cor} & {rnk} & {cor} & {rnk} & {cor} & {rnk} & {cor} & {rnk} & {cor} & {rnk} & {cor} & {rnk} & {cor} & {rnk} & {cor} \\
\midrule
\multicolumn{4}{c}{\human{Human}} & {---} & 0.787 & {---} & 0.750 & {---} & 0.564 & {---} & 0.973 & {---} & 0.589 & {---} & 0.991 & {---} & 0.664 & {---} & 0.869 & {---} & 0.669 & {---} & 0.982 & {---} & 0.817 \\
\midrule
Dir & mea &  & GPT & 1 & 0.769 & 2 & 0.736 & 1 & 0.542 & 1 & 0.913 & 1 & 0.608 & 1 & 0.999 & 1 & 0.608 & 1 & 0.889 & 1 & 0.675 & 1 & 0.875 & 1 & 0.842 \\
BT & mea & H & GPT & 2 & 0.702 & 1 & 0.991 & 2 & 0.433 & 1 & 0.834 & 2 & 0.442 & 3 & 0.870 & 2 & 0.450 & 1 & 0.980 & 2 & 0.583 & 2 & 0.829 & 3 & 0.608 \\
Dir & mea &  & DS & 2 & 0.699 & 1 & 0.965 & 3 & 0.367 & 1 & 0.958 & 3 & 0.383 & 2 & 0.975 & 2 & 0.467 & 1 & 0.894 & 2 & 0.500 & 2 & 0.802 & 2 & 0.675 \\
BT & avg & H & GPT & 2 & 0.684 & 1 & 0.975 & 3 & 0.375 & 1 & 0.860 & 2 & 0.433 & 3 & 0.872 & 3 & 0.417 & 1 & 0.937 & 2 & 0.558 & 2 & 0.800 & 3 & 0.608 \\
Dir & avg &  & GPT & 2 & 0.674 & 3 & 0.713 & 1 & 0.492 & 2 & 0.709 & 2 & 0.442 & 2 & 0.987 & 1 & 0.550 & 2 & 0.781 & 2 & 0.517 & 2 & 0.772 & 1 & 0.783 \\
BT & avg & G & GPT & 2 & 0.672 & 3 & 0.693 & 2 & 0.475 & 2 & 0.779 & 2 & 0.467 & 2 & 0.968 & 2 & 0.517 & 2 & 0.741 & 2 & 0.517 & 1 & 0.975 & 3 & 0.592 \\
BT & mea & G & GPT & 2 & 0.672 & 3 & 0.687 & 1 & 0.533 & 3 & 0.663 & 3 & 0.417 & 2 & 0.977 & 1 & 0.533 & 2 & 0.732 & 2 & 0.558 & 1 & 0.977 & 2 & 0.642 \\
BT & inf & H & GPT & 3 & 0.651 & 1 & 0.951 & 4 & 0.308 & 1 & 0.847 & 3 & 0.400 & 2 & 0.907 & 3 & 0.400 & 1 & 0.863 & 3 & 0.442 & 2 & 0.797 & 3 & 0.592 \\
BT & avg & H & DS & 3 & 0.649 & 1 & 0.962 & 2 & 0.383 & 3 & 0.644 & 4 & 0.317 & 2 & 0.921 & 2 & 0.425 & 1 & 0.949 & 4 & 0.383 & 1 & 0.948 & 3 & 0.558 \\
Dir & avg &  & DS & 3 & 0.645 & 1 & 0.965 & 3 & 0.342 & 2 & 0.800 & 5 & 0.225 & 2 & 0.946 & 4 & 0.267 & 1 & 0.947 & 3 & 0.425 & 1 & 0.835 & 2 & 0.700 \\
BT & inf & H & DS & 3 & 0.644 & 2 & 0.915 & 3 & 0.367 & 2 & 0.709 & 4 & 0.325 & 3 & 0.889 & 2 & 0.425 & 1 & 0.944 & 4 & 0.350 & 1 & 0.977 & 4 & 0.542 \\
BT & inf & G & GPT & 3 & 0.643 & 4 & 0.601 & 2 & 0.442 & 2 & 0.807 & 3 & 0.417 & 2 & 0.959 & 2 & 0.483 & 2 & 0.722 & 3 & 0.433 & 1 & 0.980 & 3 & 0.583 \\
Dir & inf &  & DS & 3 & 0.640 & 1 & 0.965 & 3 & 0.325 & 1 & 0.830 & 5 & 0.225 & 2 & 0.934 & 4 & 0.267 & 1 & 0.947 & 4 & 0.375 & 2 & 0.835 & 2 & 0.700 \\
BT & mea & H & DS & 3 & 0.636 & 2 & 0.718 & 2 & 0.392 & 2 & 0.734 & 3 & 0.400 & 3 & 0.878 & 2 & 0.483 & 1 & 0.928 & 2 & 0.533 & 2 & 0.796 & 4 & 0.500 \\
Dir & inf &  & GPT & 3 & 0.636 & 3 & 0.693 & 2 & 0.408 & 2 & 0.690 & 3 & 0.383 & 1 & 0.989 & 2 & 0.442 & 2 & 0.781 & 3 & 0.467 & 2 & 0.810 & 2 & 0.700 \\
BT & avg & G & DS & 3 & 0.634 & 4 & 0.632 & 3 & 0.367 & 3 & 0.609 & 4 & 0.325 & 2 & 0.969 & 2 & 0.450 & 1 & 0.981 & 3 & 0.475 & 1 & 0.970 & 4 & 0.558 \\
Dir & pro &  & GPT & 3 & 0.633 & 2 & 0.858 & 3 & 0.350 & 2 & 0.797 & 4 & 0.275 & 3 & 0.891 & 2 & 0.458 & 2 & 0.781 & 4 & 0.375 & 2 & 0.830 & 2 & 0.717 \\
BT & inf & G & DS & 4 & 0.610 & 4 & 0.495 & 3 & 0.350 & 3 & 0.594 & 4 & 0.308 & 2 & 0.960 & 3 & 0.425 & 1 & 0.939 & 3 & 0.433 & 1 & 0.987 & 3 & 0.608 \\
BT & mea & G & DS & 4 & 0.563 & 4 & 0.606 & 2 & 0.425 & 3 & 0.568 & 3 & 0.358 & 3 & 0.809 & 3 & 0.367 & 2 & 0.774 & 3 & 0.450 & 2 & 0.786 & 4 & 0.483 \\
BT & pro & G & GPT & 5 & 0.555 & 1 & 0.973 & 4 & 0.258 & 2 & 0.706 & 3 & 0.333 & 4 & 0.730 & 4 & 0.258 & 1 & 0.813 & 4 & 0.333 & 2 & 0.798 & 5 & 0.350 \\
BT & pro & H & GPT & 5 & 0.542 & 2 & 0.820 & 4 & 0.258 & 2 & 0.737 & 5 & 0.233 & 4 & 0.644 & 4 & 0.242 & 1 & 0.979 & 5 & 0.267 & 2 & 0.828 & 5 & 0.417 \\
Dir & pro &  & DS & 5 & 0.537 & 1 & 0.965 & 4 & 0.208 & 3 & 0.495 & 6 & 0.133 & 3 & 0.885 & 5 & 0.183 & 1 & 0.947 & 5 & 0.292 & 2 & 0.668 & 3 & 0.592 \\
BT & pro & G & DS & 5 & 0.530 & 3 & 0.690 & 5 & 0.192 & 3 & 0.643 & 5 & 0.225 & 3 & 0.859 & 4 & 0.267 & 1 & 0.980 & 5 & 0.275 & 2 & 0.762 & 5 & 0.408 \\
BT & pro & H & DS & 5 & 0.504 & 1 & 0.948 & 4 & 0.208 & 4 & 0.406 & 5 & 0.167 & 4 & 0.746 & 4 & 0.283 & 1 & 0.959 & 5 & 0.258 & 2 & 0.722 & 6 & 0.342 \\
Ask & que & H & GPT & 5 & 0.486 & 3 & 0.688 & 2 & 0.425 & 4 & 0.275 & 2 & 0.417 & 4 & 0.610 & 2 & 0.442 & 3 & 0.532 & 3 & 0.408 & 2 & 0.658 & 5 & 0.408 \\
Ask & bth & H & DS & 6 & 0.460 & 4 & 0.362 & 3 & 0.342 & 3 & 0.418 & 2 & 0.442 & 4 & 0.437 & 2 & 0.483 & 3 & 0.670 & 3 & 0.425 & 2 & 0.609 & 5 & 0.417 \\
Ask &  & H & GPT & 6 & 0.454 & 4 & 0.455 & 3 & 0.333 & 4 & 0.113 & 3 & 0.383 & 4 & 0.680 & 2 & 0.450 & 3 & 0.647 & 4 & 0.350 & 2 & 0.717 & 5 & 0.408 \\
Ask & fac & H & DS & 6 & 0.431 & 4 & 0.519 & 2 & 0.400 & 4 & 0.294 & 2 & 0.425 & 4 & 0.414 & 2 & 0.450 & 3 & 0.414 & 3 & 0.400 & 2 & 0.607 & 5 & 0.383 \\
Ask &  & G & DS & 6 & 0.430 & 5 & 0.164 & 2 & 0.425 & 4 & 0.373 & 3 & 0.400 & 4 & 0.485 & 2 & 0.442 & 4 & 0.298 & 3 & 0.408 & 2 & 0.834 & 4 & 0.467 \\
Ask &  & H & DS & 6 & 0.429 & 4 & 0.611 & 2 & 0.400 & 4 & 0.264 & 2 & 0.458 & 5 & 0.252 & 3 & 0.392 & 3 & 0.544 & 3 & 0.392 & 2 & 0.590 & 5 & 0.392 \\
Ask & bth & G & DS & 6 & 0.422 & 4 & 0.350 & 1 & 0.483 & 4 & 0.271 & 3 & 0.375 & 4 & 0.452 & 2 & 0.483 & 4 & 0.272 & 4 & 0.358 & 2 & 0.765 & 5 & 0.408 \\
Ask & que & H & DS & 6 & 0.413 & 4 & 0.501 & 1 & 0.567 & 4 & 0.301 & 3 & 0.342 & 4 & 0.416 & 2 & 0.492 & 3 & 0.531 & 3 & 0.408 & 3 & 0.193 & 5 & 0.383 \\
Ask & fac & G & GPT & 6 & 0.403 & 4 & 0.274 & 1 & 0.508 & 4 & 0.282 & 3 & 0.367 & 4 & 0.415 & 3 & 0.392 & 4 & 0.338 & 3 & 0.442 & 2 & 0.630 & 5 & 0.383 \\
Ask & bth & H & GPT & 6 & 0.401 & 4 & 0.479 & 2 & 0.467 & 5 & 0.047 & 3 & 0.383 & 5 & 0.291 & 3 & 0.383 & 3 & 0.379 & 4 & 0.342 & 2 & 0.798 & 5 & 0.442 \\
Ask & bth & G & GPT & 6 & 0.394 & 5 & 0.163 & 1 & 0.475 & 4 & 0.111 & 3 & 0.400 & 4 & 0.606 & 3 & 0.408 & 4 & 0.286 & 3 & 0.442 & 2 & 0.676 & 5 & 0.375 \\
BT &  & H & chr & 6 & 0.390 & 4 & 0.321 & 2 & 0.392 & 4 & 0.083 & 3 & 0.392 & 4 & 0.341 & 2 & 0.450 & 3 & 0.374 & 3 & 0.392 & 2 & 0.714 & 5 & 0.442 \\
Ask & fac & G & DS & 6 & 0.385 & 4 & 0.261 & 1 & 0.500 & 4 & 0.281 & 3 & 0.333 & 4 & 0.567 & 2 & 0.442 & 4 & 0.319 & 4 & 0.358 & 3 & 0.411 & 5 & 0.375 \\
Ask & fac & H & GPT & 7 & 0.383 & 4 & 0.464 & 3 & 0.350 & 4 & 0.165 & 3 & 0.333 & 4 & 0.516 & 2 & 0.425 & 3 & 0.433 & 4 & 0.317 & 3 & 0.424 & 5 & 0.408 \\
Ask & que & G & GPT & 7 & 0.376 & 5 & 0.123 & 2 & 0.467 & 4 & 0.190 & 3 & 0.392 & 4 & 0.549 & 2 & 0.450 & 4 & 0.197 & 4 & 0.358 & 2 & 0.667 & 5 & 0.367 \\
Ask &  & G & GPT & 7 & 0.374 & 5 & 0.204 & 1 & 0.475 & 4 & 0.200 & 3 & 0.400 & 4 & 0.429 & 2 & 0.425 & 4 & 0.219 & 3 & 0.408 & 2 & 0.564 & 5 & 0.417 \\
BT &  & H & blu & 7 & 0.335 & 4 & 0.302 & 3 & 0.375 & 4 & 0.228 & 3 & 0.350 & 5 & 0.334 & 3 & 0.392 & 4 & 0.325 & 3 & 0.383 & 3 & 0.315 & 6 & 0.350 \\
BT &  & G & chr & 7 & 0.317 & 5 & 0.073 & 2 & 0.433 & 5 & 0.041 & 3 & 0.383 & 5 & 0.295 & 3 & 0.350 & 5 & 0.128 & 3 & 0.392 & 2 & 0.677 & 5 & 0.400 \\
Ask & que & G & DS & 7 & 0.309 & 5 & 0.202 & 2 & 0.450 & 4 & 0.115 & 3 & 0.408 & 4 & 0.385 & 2 & 0.433 & 5 & 0.113 & 5 & 0.267 & 3 & 0.367 & 5 & 0.350 \\
BT &  & G & blu & 8 & 0.256 & 5 & 0.134 & 2 & 0.433 & 5 & 0.072 & 3 & 0.350 & 5 & 0.291 & 4 & 0.308 & 5 & 0.085 & 3 & 0.408 & 3 & 0.174 & 6 & 0.308 \\
\bottomrule
\end{tabular}
\caption{Meta-evaluation result. \textbf{Column legend:} \capleg{Var}, \capleg{BT}, and \capleg{Jdg} stand for variant, backtranslation model, and judge model, respectively. For each language, \capleg{sys} and \capleg{seg} mean system- and segment-level, respectively, while \capleg{cor} and \capleg{rnk} are the metric's correlation with human judgements and its rank (\Cref{sec:meta-eval-method} explains rank assignment). \capleg{Overall} shows the average correlation across language--level pairs (\capleg{Avg}) and its rank (\capleg{Rnk}). \textbf{Column \capleg{Type} legend:} \capleg{Dir}, \capleg{BT}, and \capleg{Ask} mean direct, backtranslation, and AskQE respectively. \textbf{Column \capleg{Var} legend:} For \capleg{Dir} and \capleg{BT}, the column indicates the prompting method for the judge: \capleg{mea} is meaning preservation (\Cref{sec:models}), while \capleg{inf}, \capleg{pro}, and \capleg{avg} are the aspect-based prompting (\Cref{sec:aspect-based-prompt}) with only one aspect rating (\capleg{inf}=inform, \capleg{pro}=promote) or both (averaged). For \capleg{Ask}, it indicates if the two aspects are applied to the fact generation (\capleg{fac}), question generation (\capleg{que}), or both (\capleg{bth}). \textbf{Column \capleg{BT} legend:} \capleg{H} and \capleg{G} mean Haiku and GLM respectively. \textbf{Column \capleg{Jdg} legend:} \capleg{DS}, \capleg{chr}, and \capleg{blu} mean DeepSeek, chrF++, and BLEU, respectively; the latter two aren't judge models but are included in the column for compactness.}\label{tab:meta-eval}
\end{table*}

\end{document}